\documentclass[10pt,letterpaper,twocolumn]{article}
\usepackage[T1]{fontenc}
\usepackage{lmodern}
\usepackage{times}

\usepackage{titlesec}
\titlespacing*{\section}{0pt}{12pt plus 2pt minus 2pt}{6pt}
\titlespacing*{\subsection}{0pt}{10pt plus 2pt minus 2pt}{5pt}
\titlespacing*{\paragraph}{0pt}{9pt plus 1pt minus 1pt}{.6em}
\usepackage[letterpaper,textwidth=7.04in,textheight=9.45in,top=0.70in,hcentering,columnsep=0.26in,footskip=27pt]{geometry}
\usepackage{graphicx,booktabs,multirow,amsmath,amssymb,xcolor}
\usepackage{microtype,caption,etoolbox}
\usepackage[round,authoryear]{natbib}
\usepackage{hyperref}
\definecolor{paperblue}{HTML}{164A76}
\hypersetup{colorlinks=true,linkcolor=paperblue,citecolor=paperblue,urlcolor=black,
pdftitle={What Persists Across Directions? Shared Temporal Modeling for Event-Based Tiny Object Detection},
pdfauthor={Wuzhou Quan, Mingqiang Wei},
pdfsubject={Event-based vision and tiny object detection}}
\setcitestyle{authoryear,round,citesep={,},aysep={,},yysep={,}}
\makeatletter
\patchcmd{\@maketitle}{\LARGE}{\fontsize{16}{19}\selectfont\bfseries}{}{}
\patchcmd{\@maketitle}{\vskip 2em}{\vskip .3em}{}{}
\patchcmd{\@maketitle}{\vskip 1.5em}{\vskip 1.2em}{}{}
\patchcmd{\@maketitle}{\vskip 1em}{\vskip 0pt}{}{}
\patchcmd{\@maketitle}{\vskip 1.5em}{\vskip .2em}{}{}
\makeatother

\title{What Persists Across Directions?\\
Shared Temporal Modeling for Event-Based Tiny Object Detection}
\author{\makebox[136pt]{Wuzhou Quan}\makebox[136pt]{Mingqiang Wei}\\[3pt]
  \normalsize School of Computer Science and Technology, Nanjing University of Aeronautics and Astronautics, Nanjing, China\\[1pt]
  \small\makebox[136pt]{\href{mailto:q.wuzhou@gmail.com}{\texttt{q.wuzhou@gmail.com}}}%
  \makebox[136pt]{\href{mailto:mingqiang.wei@gmail.com}{\texttt{mingqiang.wei@gmail.com}}}}
\date{}

\begin{document}
\twocolumn[{
\begin{@twocolumnfalse}
\maketitle

\vspace{-6pt}
\renewcommand{\abstractname}{\large Abstract}
\begin{abstract}
\noindent
A distant drone can cross several pixels without triggering the same pixel in consecutive time bins. Yet a small region can remain active throughout the crossing, whichever way the drone flies. This local persistence offers a common cue for detecting tiny objects across motion directions. On EV-UAV, we freeze an encoder trained on all four motion directions, then train a linear classifier on events from one direction and test it on the other three. Temporal context improves transfer at both intermediate encoder stages, where a cell can capture repeated target activity while limiting background clutter. We use this shared cue to build \textbf{AnisoLine}, a sparse detector that identifies the events generated by tiny objects. A spatial filter captures local shape, while a temporal filter reads activity at a fixed location. Each additional time step requires just one weight matrix per block. With 153K parameters, AnisoLine-Tiny achieves 92.21\% event IoU and detects 95.85\% of target instances in 50\,ms windows. On four Raspberry Pi~4B cores, the quantized model processes recordings at twice real time.\par
\end{abstract}
\vspace{5pt}
\end{@twocolumnfalse}
}]

\suppressfloats[t]
\begin{figure}[t]
\centering
\includegraphics[width=.89\columnwidth]{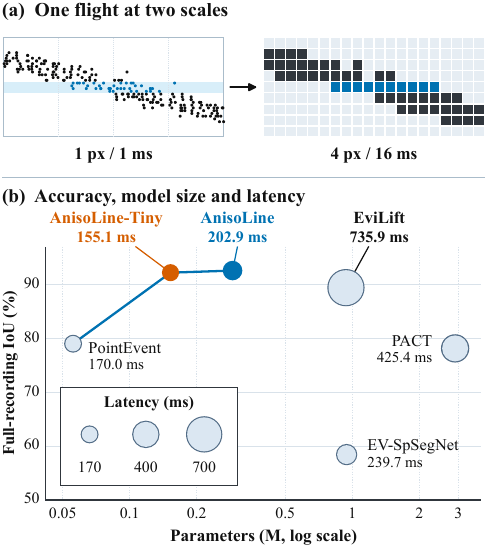}
\caption{\textbf{One flight at two scales.} (a) Within the blue band, no pixel fires in adjacent 1\,ms bins. A single $4\times4$ cell is active in ten consecutive 16\,ms bins. (b) The line traces the size--IoU frontier on full recordings. Circle area encodes mean RTX 3060 latency (Table~\ref{tab:desktop}).}
\label{fig:teaser}
\end{figure}

\section{Introduction}
Event cameras record changes in brightness at individual pixels~\citep{gallego2022event}. Detecting a distant drone is difficult because the few events it generates in a short interval can resemble those from a moving leaf or edge. A longer interval reveals motion, but the drone may already have left the pixels where it first appeared.

Consider two drones crossing the same region in opposite directions. Their trajectories have opposite slopes in space and time. Estimating velocity requires distinguishing the two paths. Yet in both cases the region stays active as the drone moves from pixel to pixel. Can a cue learned from motion in one direction help detect targets moving in others?

Figure~\ref{fig:teaser}a shows how scale affects this persistence. A temporal filter at a single pixel sees an intermittent signal. Over the same interval, a filter at a fixed location on a coarser grid sees a continuous run of events. Coarsening further brings unrelated events into the cell.

On EV-UAV, we fit a linear classifier to frozen features from one motion direction at a time. At both intermediate encoder stages, including neighboring time bins improves its mean ROC-AUC on the other three directions. To relate these gains to local persistence, we compare how often target and background sites have active temporal neighbors after accounting for local occupancy. In 22 of 24 test recordings, the contrast peaks at the third stage, with a spatial pitch of four pixels and a time step of 16\,ms.

Our detector, \textbf{AnisoLine}, uses this shared cue to label each event as target or background. At each scale, a spatial filter captures local shape and a temporal filter tracks activity in a single cell. Different trajectories through that cell use the same temporal weights. Extending the temporal filter by one step adds one weight matrix per block. A coupled filter needs a matrix at every spatial offset, or nine times as many for a $3\times3$ neighborhood.

\begin{figure*}[t]
\centering
\includegraphics[width=\textwidth]{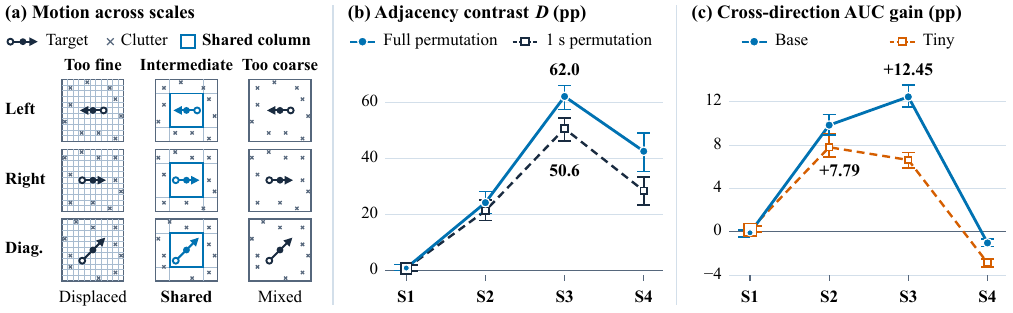}
\caption{\textbf{When does persistence distinguish a target from clutter?} (a) A target can stay in the same cell across time despite moving in different directions. At the coarsest scale, background events enter the cell. (b) Target--background adjacency contrast peaks at the third encoder stage under two ways of permuting time. (c) A temporal readout improves cross-direction ROC-AUC over its center-only control at the two intermediate stages. Bars show 95\% bootstrap intervals over test recordings.}
\label{fig:scale}
\end{figure*}
\newpage
Both AnisoLine and its smaller variant, AnisoLine-Tiny, lie on the parameter--IoU frontier (Figure~\ref{fig:teaser}b). On EV-UAV, AnisoLine reaches $92.60\%$ event IoU with $290$K parameters. Tiny retains over $92\%$ event IoU with $153$K parameters and runs $2.14\times$ as fast as EviLift on a desktop CPU (Table~\ref{tab:desktop}). On the reversed split, longer temporal support improves precision for shared filters. Much of AnisoLine's gain over coupled filters comes from suppressing bursts of background activity.

\section{Related Work}
\paragraph{Event-based tiny object detection.}
The EV-UAV benchmark evaluates tiny object detection with event-level annotations. Its baseline, EV-SpSegNet, labels individual events with a sparse encoder--decoder~\citep{chen2025evuav}. SpTopoNet learns topological constraints on trajectories~\citep{he2026sptoponet}. LineNet-Ev exploits the local linearity of events in space and time~\citep{tabia2026linenet}.

PACT aligns evidence along estimated motion~\citep{guo2026pact}. PointEvent accumulates evidence over ordered events \citep{wu2026pointevent}. LeDet updates predictions as events arrive~\citep{ji2026ledet}. EviLift preserves fine detail across scales and shows how coherent clutter can mimic a target~\citep{yang2026evilift}. We measure how long both targets and clutter keep a region active, then test whether this cue transfers across motion directions.

\paragraph{Spatial and temporal filters.}
Video networks factor space and time in parallel or in sequence~\citep{qiu2017p3d,tran2018closer}. In sparse networks~\citep{graham2018submanifold}, the hybrid kernel of \citet{choy2019minkowski} connects a spatial neighborhood to a temporal axis. AnisoLine applies separate filters along these two supports and combines their responses at each active site.

\section{Method}
\subsection{Measuring persistence across scales}
An event $(x,y,t,p)$ reports pixel coordinates, time and polarity. We group events into active sites, starting at one pixel and one millisecond. The four encoder stages S1--S4 have spatial pitches of $1,2,4,8$ pixels and temporal steps of $1,4,16,64$\,ms, respectively. We measure persistence by propagating event support through the encoder, whose neighboring receptive fields can overlap (Figure~\ref{fig:scale}a shows disjoint cells for clarity).

\paragraph{Controlling for occupancy.}
Let $A$ denote the active sites in one recording at a given stage. A spatial column $c$ contains $k_c$ active bins within the $T$ time bins spanned by that recording. A dense column can have many active neighbors even if time carries no information. Under a uniform permutation of the $T$ bins, any two occupied bins are adjacent with probability $2/T$. Averaging over the two neighbors of an active site gives an expected occupancy of $(k_c-1)/T$.

For an active site $(c,t)$, we measure excess adjacency
\begin{equation}
 r_{c,t}=\frac{\mathbf{1}_{(c,t-1)\in A}+\mathbf{1}_{(c,t+1)\in A}}{2}
          -\frac{k_c-1}{T}.
 \label{eq:adj}
\end{equation}
Neighbors beyond the recording count as inactive. We separate sites reached by a target event ($F$) from sites reached only by background ($B$). The contrast $D=100(\bar r_F-\bar r_B)$ measures the difference in percentage points (pp). Each recording contributes equally.

\paragraph{Where contrast peaks.}
Across the 24 official test recordings, $D$ rises from $1.0$ to $24.2$ to $62.0$\,pp, then falls to $42.5$\,pp (Figure~\ref{fig:scale}b). S3 has the highest contrast in 22 recordings. Permuting time within one-second intervals preserves this peak. The S3 advantage over S4 is $19.49$\,pp (paired 95\% bootstrap interval $13.68$--$25.19$\,pp).

\begin{figure*}[t]
\centering
\includegraphics[width=\textwidth]{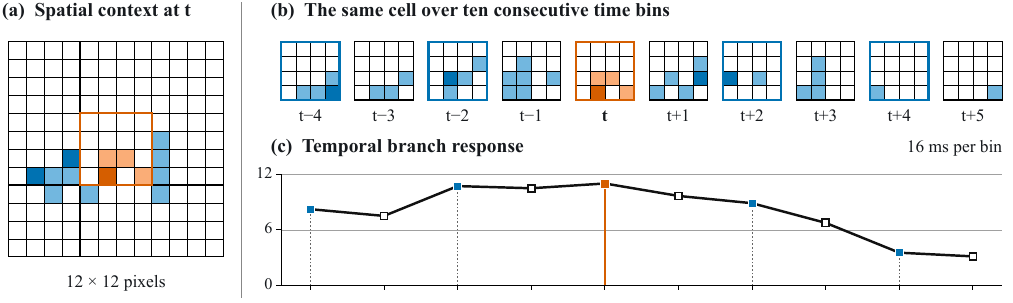}
\caption{\textbf{Two views of the same target.} (a) The orange outline marks the query cell at time $t$. (b) Each grid shows the same $4\times4$ pixels in a successive time bin. Darker pixels in (a) and (b) indicate more target events. (c) The temporal response of one AnisoLine-Tiny channel before fusion. We show the channel with the largest response at $t$. Colored frames in (b) and filled squares in (c) mark the five bins sampled for the query. Both views use the flight in Figure~\ref{fig:teaser}a.}
\label{fig:trace}
\end{figure*}

\subsection{Testing transfer across motion directions}
We freeze each backbone after training it on all four motion directions and examine the first block at each encoder stage. We estimate local motion from the displacement between the median target positions in the two halves of a 128\,ms window. We group windows by the dominant signed axis and pair target events with nearby background events.

We fit a logistic readout on validation events from one direction and test it on each of the three remaining directions. For each of the twelve ordered pairs, we compute ROC-AUC on the matched test events. We report the mean across pairs and bootstrap test recordings with the readouts fixed.

\pagebreak[3]
A center-only control retains the same incoming features and removes all off-center temporal taps in the probed block. At S3, the readout for AnisoLine reaches $94.92\%$ cross-direction AUC with temporal context and $82.48\%$ for the center alone. Shuffling the time indices while keeping site features fixed reduces AUC to $80.32\%$.

Both models gain from the neighboring bins at S2 and S3 (Figure~\ref{fig:scale}c). For AnisoLine, the gains over the center are $9.83$ and $12.45$\,pp. For Tiny they are $7.79$ and $6.62$\,pp. For both models, the gains are negligible at S1 and negative at S4.

\subsection{Shared temporal modeling}
\label{sec:model}
\paragraph{A spatial view and a temporal view.}
Figure~\ref{fig:trace} follows 39 target events within one cell over 160\,ms. In any single time bin only a few of its pixels fire. A spatial filter can use nearby activity to describe the target's local shape. Across bins, the occupied pixels shift while the cell remains active. A temporal filter can use that continuity without estimating a direction for the target.

At an active query $q=(c,t)$ with $C$-channel feature $X_q$, let $\mathcal S$ contain the offsets of a $3\times3$ spatial patch. Let $\mathcal T$ be a set of temporal offsets. The two branches aggregate features as
\begin{align}
 S_q &= \sum_{u\in\mathcal S} W_u X_{c+u,t}, &
 H_q &= \sum_{j\in\mathcal T} V_j X_{c,t+j}.
 \label{eq:branches}
\end{align}
Inactive sites contribute zero. Each matrix $V_j$ acts at one temporal lag. A leftward and a rightward trajectory can therefore use the same matrix even when they activate different pixels within the cell. The spatial path still sees how those pixels relate to the surrounding neighborhood.

\newpage
\paragraph{Combining evidence.}
We normalize active features within each sample using single-group normalization~\citep{wu2018group,yang2026evilift}, then apply GELU. A learned function of $X_q$ assigns two weights per channel with a softmax across the branches. The weighted sum is projected back to the input width and combined with a residual connection.

\paragraph{Cost of a longer window.}
Adding two temporal lags to a coupled $3\times3$ kernel requires $18C^2$ weights. The shared temporal branch needs only $2C^2$, a ninefold reduction. With five temporal lags, the two branches use $(9+5)C^2$ kernel weights, compared with $45C^2$ for the coupled kernel.

\begin{table*}[t]
  \centering
  \caption{\textbf{Tiny object detection on EV-UAV.} We report event IoU, target event recall (ACC) and instance detection probability ($P_d$) as percentages. $F_a$ is in units of $10^{-4}$.}
  \label{tab:main_results}
  \normalsize
  \renewcommand{\arraystretch}{1.52}
  \setlength{\tabcolsep}{0pt}
  \begin{tabular*}{\textwidth}{@{\extracolsep{\fill}}lccccc@{\hspace{13pt}}cccc@{}}
    \toprule
    \multirow{2}{*}{\textbf{Method}} & \multirow{2}{*}{\shortstack{\textbf{Params}\\\textbf{(M)} $\downarrow$}} &
    \multicolumn{4}{c}{\textbf{Official} ($99$ train, $24$ test)} &
    \multicolumn{4}{c}{\textbf{Reversed} ($24$ train, $99$ test)} \\
    \cmidrule(r{6.5pt}){3-6}\cmidrule{7-10}
    & & \textbf{IoU} $\uparrow$ & \textbf{ACC} $\uparrow$ & $P_d$ $\uparrow$ & $F_a$ $\downarrow$ & \textbf{IoU} $\uparrow$ & \textbf{ACC} $\uparrow$ & $P_d$ $\uparrow$ & $F_a$ $\downarrow$ \\
    \midrule
    RVT~\citep{gehrig2023rvt} & 9.900 & 43.21 & 51.38 & 60.35 & 55.6800 & \multicolumn{4}{c}{\multirow{4}{*}{Not available}} \\
    COSeg~\citep{an2024coseg} & 23.400 & 51.89 & 60.93 & 71.32 & 9.2100 & \multicolumn{4}{c}{} \\
    SpTopoNet~\citep{he2026sptoponet} & 4.400 & 66.62 & 74.43 & 83.36 & 1.2900 & \multicolumn{4}{c}{} \\
    LineNet-Ev~\citep{tabia2026linenet} & 0.230 & 78.64 & 87.99 & --- & --- & \multicolumn{4}{c}{} \\
    EV-SpSegNet~\citep{chen2025evuav} & 4.000 & 55.18 & 65.02 & 77.53 & 1.6300 & 24.05 & 57.01 & 59.78 & 0.3977 \\
    PACT~\citep{guo2026pact} & 2.900 & 75.90 & 80.05 & 91.84 & 0.7600 & 39.89 & 72.86 & 80.97 & 0.1531 \\
    PointEvent~\citep{wu2026pointevent} & \textbf{0.120} & 76.66 & 83.29 & 94.57 & 0.1100 & 55.99 & 75.33 & 80.96 & 0.3855 \\
    LeDet~\citep{ji2026ledet} & 0.160 & 88.98 & 95.41 & \underline{95.73} & 0.0930 & 71.81 & \underline{87.35} & \textbf{89.68} & 0.1630 \\
    EviLift~\citep{yang2026evilift} & --- & 91.49 & 95.69 & 94.71 & \underline{0.0636} & \underline{79.88} & 87.13 & 84.08 & 0.0753 \\
    \midrule
    \textbf{AnisoLine-Tiny (Ours)} & \underline{0.153} & \underline{92.21} & \textbf{97.33} & \textbf{95.85} & 0.0703 & 79.76 & 85.30 & 85.23 & \textbf{0.0555} \\
    \textbf{AnisoLine (Ours)} & 0.290 & \textbf{92.60} & \underline{96.68} & 94.90 & \textbf{0.0596} & \textbf{81.23} & \textbf{88.60} & \underline{85.36} & \underline{0.0632} \\
    \bottomrule
  \end{tabular*}
\end{table*}

\paragraph{Event-level segmentation.}
We average coordinates and polarity at each occupied input site. A sparse encoder coarsens space and time together through the four scales. The temporal path uses five taps with unit or doubled spacing. Inverse convolutions and skip connections restore the original active sites. A binary head assigns each event a target score, which we threshold to obtain the set of predicted target events. The two variants differ in feature width. Training combines the spatiotemporal correlation loss of \citet{chen2025evuav} with soft Dice loss~\citep{milletari2016vnet}.

\section{Experiments}
\subsection{Evaluation protocol}
\paragraph{Data.}
EV-UAV~\citep{chen2025evuav} has 99 training, 24 validation and 24 test recordings. For the reversed split we exchange the training and test sets, keep the validation set and retrain each model from scratch.

\newpage
\paragraph{Metrics.}
We evaluate detection at the event and instance levels. We pool event counts across recordings to compute event IoU and target event recall (ACC).

In each 50\,ms window, we count a target instance as detected if the model recovers at least one of its events. $P_d$ is the fraction of detected instances. $F_a$ counts false components per pixel per window.

\paragraph{Model selection.}
We use AdamW~\citep{loshchilov2019adamw} and select checkpoints by validation IoU. Table~\ref{tab:main_results} reports results from seed 37 for both variants, evaluated at threshold~$0.9$.

\paragraph{Comparisons.}
Table~\ref{tab:main_results} uses published scores on the official split, including concurrent methods LeDet and EviLift.

We take RVT and COSeg results from the EV-UAV benchmark~\citep{chen2025evuav}. Figure~\ref{fig:teaser}b shows our full-recording IoU and latency measurements. We use PACT's published parameter count (2.9M) and count parameters directly for the other models in the plot.

\subsection{Detection results}
\paragraph{Official split.}
With $290$K parameters, AnisoLine achieves \textbf{92.60\%} event IoU, surpassing EviLift by $1.11$\,pp. Tiny reaches \textbf{92.21\%} event IoU and leads in both ACC and $P_d$, recovering $97.33\%$ of target events and detecting $95.85\%$ of target instances.

Compared with the similarly sized LeDet ($160$K), Tiny improves IoU by $3.23$\,pp and $P_d$ by $0.12$\,pp. Across three training seeds, AnisoLine averages $92.02\%$ IoU (SD $0.54$\,pp).

\newpage
\paragraph{Reversed split.}
AnisoLine reaches $81.23\%$ IoU, $1.35$\,pp above EviLift. LeDet detects a larger fraction of target instances, but labels $59{,}320$ background events as targets compared with $24{,}863$ for AnisoLine. AnisoLine improves IoU over LeDet in 70 of 99 recordings, with a median gain of $1.94$\,pp. Tiny achieves $79.76\%$ IoU and the lowest $F_a$ in the reversed comparison.

Raising the recovery criterion from one event to half the target events per window narrows LeDet's $P_d$ lead over AnisoLine from $4.32$ to $1.21$\,pp.

\paragraph{Trajectories in clutter.}
Figure~\ref{fig:overview} illustrates two distinct errors. On \texttt{test\_023}, the target changes direction in dense clutter. AnisoLine recovers $3{,}981$ of $4{,}400$ target events, while PACT recovers $632$. On \texttt{test\_008}, a vertical streak runs beside the target. The two methods produce similar numbers of false positives ($402$ and $394$), yet miss $49$ and $555$ target events, respectively.

\paragraph{Threshold sensitivity.}
Because target events make up $3.44\%$ of the official test set, we examine precision at high recall and recall at low false positive rates. AnisoLine and Tiny reach $97.30\%$ and $97.25\%$ event-level average precision (Figure~\ref{fig:thresholds}). At $95\%$ recall, precision is $96.52\%$ and $96.03\%$. Tiny achieves the highest overall ROC-AUC ($0.9964$), while AnisoLine leads Tiny by $3.18$\,pp in recall at a $0.1\%$ false positive rate ($92.70\%$ vs.\ $89.52\%$, Figure~\ref{fig:thresholds}b). \looseness=-1 As the threshold ranges from $0.1$ to $0.9$, IoU spans $92.31$--$92.61\%$ for AnisoLine and $91.49$--$92.21\%$ for Tiny.

\onecolumn
\noindent\begin{minipage}{\textwidth}
\captionsetup{type=figure}
  \centering
  \includegraphics[width=\textwidth]{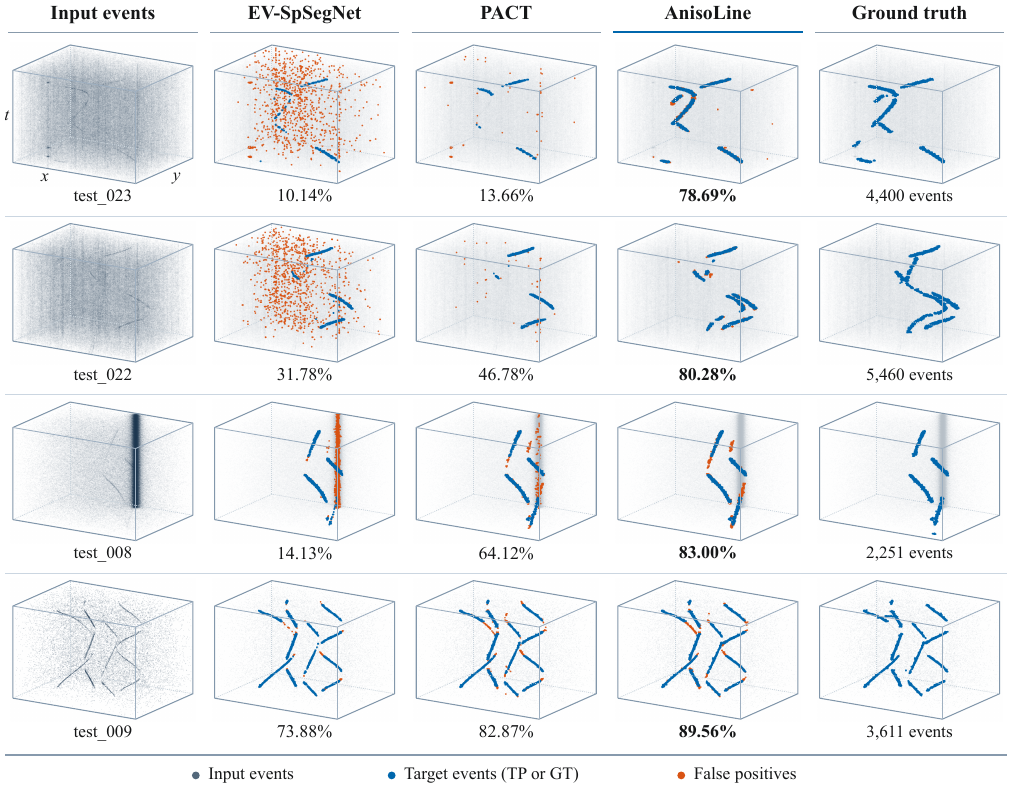}
  \caption{\textbf{Event trajectories in four eight-second recordings from the official EV-UAV test set.} Time runs upward. Each row uses a fixed view and a common event density map. Blue traces show true positives in the prediction columns and all target events in the last column. Orange marks false positives. Scores give per-recording event IoU.}
  \label{fig:overview}
\end{minipage}\par
\vspace{1.1em}
\noindent\begin{minipage}{\textwidth}
  \captionsetup{type=figure}
  \centering
  \includegraphics[width=\textwidth]{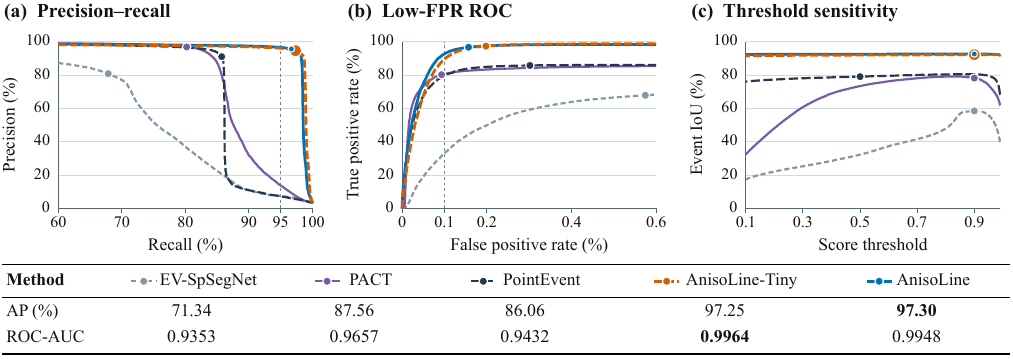}
  \caption{\textbf{Event-level detection across thresholds on all 24 official test recordings.} Dots mark a threshold of $0.5$ for PointEvent and $0.9$ for the other models. Vertical guides mark $95\%$ recall in (a) and $0.1\%$ false positive rate in (b). AP and ROC-AUC use the full score range. Panel (c) sweeps the decision threshold from $0.10$ to $0.99$.}
  \label{fig:thresholds}
\end{minipage}\par
\twocolumn[{
\begin{minipage}{\textwidth}
\captionsetup{type=table}
\centering
\caption{\textbf{Kernel layout and temporal support on the reversed split.} All models use the same four scales and threshold $0.9$. Short support uses three consecutive taps. Long support uses five taps with alternating spacing. The shared models in this comparison average the two branches. Precision and recall are event-level percentages.}
\label{tab:ablation}
\normalsize
\renewcommand{\arraystretch}{1.37}
\setlength{\tabcolsep}{0pt}
\begin{tabular*}{\textwidth}{@{\extracolsep{\fill}}llrrrrr@{}}
\toprule
\textbf{Kernel layout} & \textbf{Support} & \textbf{Params (K)} & \textbf{IoU (\%)} & \textbf{Precision} & \textbf{Recall} & \textbf{Change in IoU (pp)}\\
\midrule
\multirow{2}{*}{Coupled 3D} & Short & 362.8 & 55.47 & 64.31 & 80.13 & \multirow{2}{*}{$-2.96$}\\
& Long & 496.4 & 52.51 & 56.79 & 87.46 &\\
\midrule
\multirow{2}{*}{Shared temporal} & Short & 252.0 & 52.30 & 59.40 & 81.40 & \multirow{2}{*}{$+28.91$}\\
& Long & 266.8 & \textbf{81.21} & \textbf{92.41} & 87.01 &\\
\bottomrule
\end{tabular*}
\end{minipage}\par
\vspace{16pt}
\begin{minipage}{\textwidth}
\captionsetup{type=figure}
\centering
\includegraphics[width=\textwidth]{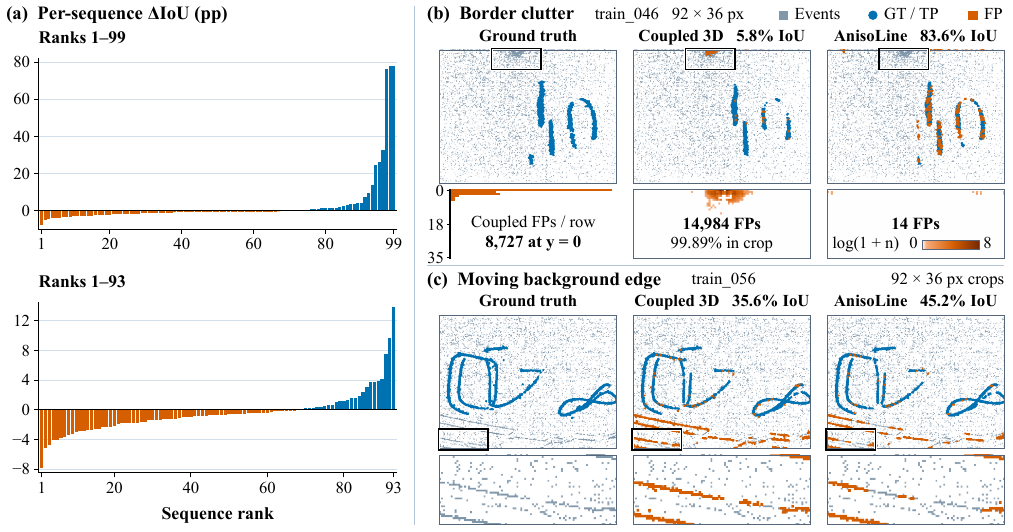}
\caption{\textbf{Which recordings drive the gain?} (a) Per-recording change in IoU from the long coupled model to the full AnisoLine on the reversed split. The lower plot expands the first 93 ranks. (b) False positives accumulate along a sensor border. The crops show log event density. (c) A moving background edge generates a coherent trace in both predictions. Blue marks target events and orange marks false positives.}
\label{fig:diag}
\end{minipage}\par
\vspace{15pt}
}]
\subsection{When does a longer window help?}
We compare shared and coupled filters in the same sparse pyramid (Table~\ref{tab:ablation}).

\paragraph{Precision drives the difference.}
With long support both layouts recover about $87\%$ of the target events, but precision rises from $56.79\%$ for coupled filters to $92.41\%$ for shared filters. The extra support costs $14{,}848$ parameters in the shared model and $133{,}632$ in the coupled model.

Longer support raises IoU by $28.91$\,pp for the shared model and lowers it by $2.96$\,pp for coupled 3D. With long support, replacing equal weights with learned weights raises IoU from $81.21\%$ to $81.23\%$ on the reversed split and from $91.90\%$ to $92.60\%$ on the official split.

\newpage
\paragraph{Which scenes benefit?}
AnisoLine gains $28.72$\,pp in pooled IoU over the long coupled model. Most of this gain comes from six recordings with large improvements (Figure~\ref{fig:diag}a), with a median change of $-0.62$\,pp across all 99 recordings.

On \texttt{train\_046}, AnisoLine suppresses a burst of false positives along the sensor border, raising IoU from $5.8\%$ to $83.6\%$ (Figure~\ref{fig:diag}b). Moving edges can also produce persistent traces, leading to false positives in both models (Figure~\ref{fig:diag}c).

On the official split, AnisoLine achieves $92.60\%$ IoU with $20\%$ fewer parameters than the short coupled model ($92.46\%$ IoU).

\twocolumn[{
\begin{minipage}{\textwidth}
\captionsetup{type=figure}
\centering
\includegraphics[width=0.94\textwidth]{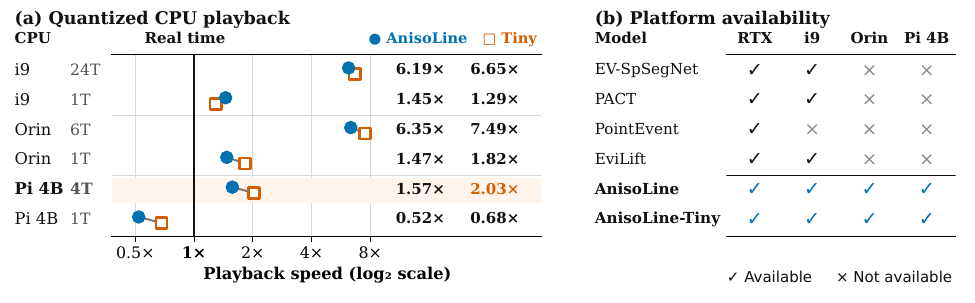}
\caption{\textbf{CPU playback and platform support on EV-UAV.} (a) Playback speed is the total duration of the 24 test recordings divided by total inference time. The vertical line marks real time ($1\times$). (b) Check marks indicate the platforms supported by each evaluated implementation.}
\label{fig:cpu}
\end{minipage}\par
\vspace{12pt}
\begin{minipage}{\textwidth}
\captionsetup{type=table}
\centering
\caption{\textbf{Desktop inference on EV-UAV.} Latency is averaged over the 24 test recordings. Playback speed is recorded duration divided by inference time.}
\label{tab:desktop}
\normalsize
\renewcommand{\arraystretch}{1.24}
\setlength{\tabcolsep}{0pt}
\begin{tabular*}{\textwidth}{@{\extracolsep{\fill}}lccc@{}}
\toprule
\multirow{2}{*}{\textbf{Method}} & \textbf{RTX 3060} & \multicolumn{2}{c}{\textbf{i9-9920X (24 threads)}} \\
\cmidrule(l){3-4}
 & \textbf{Latency (ms)} & \textbf{Latency (ms)} & \textbf{Playback speed} \\
\midrule
EV-SpSegNet & 239.7 & 6151 & $1.27\times$ \\
PACT & 425.4 & 7236 & $1.08\times$ \\
PointEvent & 170.0 & \multicolumn{2}{c}{Not available} \\
EviLift & 735.9 & 6341 & $1.23\times$ \\
\midrule
\textbf{AnisoLine} & 202.9 & 3791 & $2.06\times$ \\
\textbf{AnisoLine-Tiny} & 155.1 & \textbf{2961} & $\mathbf{2.63\times}$ \\
\bottomrule
\end{tabular*}
\end{minipage}\par
\vspace{13pt}
}]
\subsection{Desktop and embedded inference}
We process the 24 buffered EV-UAV test recordings ($187.1$\,s in total) in chunks of up to $150$K events.

\paragraph{Embedded playback.}
On four Raspberry Pi~4B cores, quantized AnisoLine-Tiny plays back the recordings at \textbf{twice real time} ($2.03\times$). It reaches $1.82\times$ real time on a single Jetson Orin Nano CPU core and $6.65\times$ on the 24-thread i9-9920X (Figure~\ref{fig:cpu}a).

With 8-bit weights and activations, Tiny achieves $91.12\%$ event IoU with $0.15$\,MiB of weights. The full model achieves $92.45\%$ with $0.28$\,MiB.

\paragraph{Desktop inference.}
On the same i9, Tiny runs $2.14\times$ as fast as EviLift when both use full precision (Table~\ref{tab:desktop}).

\newpage
\section{Conclusion}
Whether a drone crosses a region from left to right or from right to left, it can keep the same cell active as different pixels fire. At both intermediate encoder stages, temporal context helps a linear classifier trained on one motion direction recognize targets moving in others. The contrast in persistence between targets and clutter peaks at the third stage.

AnisoLine shares the same temporal filter across motion directions. Reading activity at a fixed location lets the detector extend its temporal support with one additional weight matrix per lag in each block. On the reversed split, longer support improves precision for shared filters, and the full model suppresses bursts of background activity. On the official split, Tiny detects $95.85\%$ of target instances and achieves $92.21\%$ event IoU with $153$K parameters. On four Raspberry Pi~4B cores, quantized Tiny processes buffered recordings at twice real time.

Target speed and sensor resolution affect how long a target stays in one cell. Measuring adjacency contrast on a new sensor could guide the choice of spatial and temporal scales. Moving background edges remain a challenge because they can sustain the same pattern of activity.

\smallskip
{\small\noindent\textbf{LLM Use Statement.} The authors used Codex, Gemini and DeepSeek for language polishing of this manuscript.\par}

\twocolumn

\end{document}